\documentclass[runningheads]{llncs}

\usepackage{eccv}
\usepackage{eccvabbrv}

\usepackage[dvipsnames]{xcolor}
\usepackage{graphicx}
\usepackage{booktabs}
\usepackage{amsmath}
\usepackage{amssymb}
\usepackage{pifont}
\usepackage{flafter}
\usepackage{float}
\usepackage[breaklinks,colorlinks,allcolors=eccvblue,hyperfootnotes=false]{hyperref}

\begin{document}
	
	\title{LoViF 2026 The Third Challenge on Day and Night Raindrop Removal for Dual-Focused Images: Methods and Results}
	\titlerunning{LoViF 2026 The Third Challenge}
	
\author{
	Suhang Yao\textsuperscript{$\dagger$} \and
	Yeying Jin\textsuperscript{$\dagger$} \and
    Sen Liang\textsuperscript{$\dagger$} \and
    Zhibo Chen\textsuperscript{$\dagger$} \and
	Xin Li\textsuperscript{$\dagger$} \\
	Jiagao Hu \and
	Zepeng Wang \and
	Fuhao Li \and
	Yuxuan Chen \and
	Fei Wang \and 
	Daiguo Zhou \and
	Zefan Feng \and
	Han Zhang \and
	Runzhe Li \and
	Kui Jiang \and 
	Xiaopeng Fan \and
	Zhenyu Ding \and
	Yuhan Zheng \and
	Haotian Si \and
	Changtong Wu \and 
	Yixuan Li \and
	Yang Yang \and
	Anh-Kiet Duong \and
	Petra Gomez-Kr\"amer \and
	Jean-Michel Carozza \and \\
	Kostiantyn Khabarlak \and
	Huilin Zhao \and
	Xing Xu \and
	Chuan Chen \and
	Yeming Lao \and
	Wenjing Xun \and
	Haodian Wang
}
	\authorrunning{S. Yao, Y. Jin, S. Liang, Z. Chen, X. Li et al.}
	
	\institute{
	}
	
	\maketitle
	
	\renewcommand{\thefootnote}{}
	\footnotetext{$^{\dagger}$S. Yao, Y. Jin, S. Liang, Z. Chen and X. Li are the challenge organizers. The contact details can be found in the \hyperref[organizers]{Appendix}. Corresponding author: Xin Li (xin.li@ustc.edu.cn)}
	\footnotetext{The other authors are participants in LoViF 2026 The Third Challenge on Day and Night Raindrop Removal for Dual-Focused Images.}
	\footnotetext{The LoViF 2026 website:~\url{https://lovif-eccv2026-workshop.github.io/}}
	\footnotetext{The Competition website:~\url{https://www.codabench.org/competitions/16614/}}
	\footnotetext{The Raindrop Clarity database:~\url{https://github.com/jinyeying/RaindropClarity}}
	\renewcommand{\thefootnote}{\arabic{footnote}}
	\setcounter{footnote}{0}
	
	\begin{abstract}
	This paper reports the results of LoViF 2026 The Third Challenge on Day and
	Night Raindrop Removal for Dual-Focused Images, held in conjunction with ECCV
	2026. The challenge continues to use the real-world Raindrop Clarity
	dataset~\cite{jin2024raindrop}, which comprises daytime and nighttime scenes
	captured with the camera focused either on the background or on adherent
	raindrops. The split is unchanged from the preceding edition: 14,139 images
	are used for training, 407 for validation, and 593 for testing. The challenge
	provides a common benchmark for raindrop removal across different illumination
	and focus conditions. In total, 82 participants took part. During development,
	19 teams made 715 submissions; seven teams received final scores and submitted
	fact sheets. This report specifies the evaluation protocol, analyzes the final
	results, and summarizes the submitted methods. The project website is
	available at
	\url{https://lovif-eccv2026-workshop.github.io/}.
\end{abstract}

	\section{Introduction}
\label{sec:intro}

Image deraining is a fundamental problem in low-level vision that seeks to
recover clear scene content from images degraded by rain
streaks~\cite{yang2017deepRain100HL} or adherent
raindrops~\cite{qian2018attentiveRainDrop}. In addition to improving visual
quality, effective restoration can support downstream visual perception,
including autonomous-driving perception~\cite{jarvisir2025}. The broader
image-restoration literature has progressed from trainable iterative models
and persistent-memory, residual, and attention networks to multi-stage and
streamlined convolutional baselines
~\cite{chen2016trainable-denoise3,tai2017memnet-densely-15,
	zhang2020residual-densely-16,zhang2019residual-attention-18,
	mei2020pyramid-attention-19,zamir2021mprnet,chen2022simpleNAFNet}. Surveys and
comparative studies systematize these backbone choices and examine their
accuracy--efficiency trade-offs
~\cite{su2022survey-6,chen2024comparative}.
Complementary designs improve robustness to realistic or unseen degradations
through omni-frequency region-adaptive representations and causality-inspired
distortion-invariant learning~\cite{li2021omni,li2023dil}.

Transformer-based methods subsequently broadened the use of contextual
information. Representative designs employ pre-training, U-shaped attention,
high-resolution restoration blocks, or multi-axis operations
~\cite{chen2021pre,wang2022uformer-transformer,
	zamir2022restormer_deblur-transformer,tu2022maxim,chen2023hat}. Recent
deraining systems further exploit sparse attention, multi-scale implicit
representations, frequency-domain modeling, and state-space layers
~\cite{chen2023sparse,chen2024bidirectional,
	gao2024efficientCisdiInfo-MFDehazNet,xiao2022imageTransformerDerain,
	wu2024rainmamba,zou2024freqmambaDerain,guo2024mambair}. These developments are
complemented by methods that learn transferable degradation representations
or explicitly adapt their processing to the observed distortion
~\cite{purohit2021spatially-simulate4,tang2024residualRCoT}.
For compressed-image super-resolution, dynamic prompts have also been used to
accommodate heterogeneous codecs and degradation levels~\cite{li2024ucip}.

Diffusion models constitute a complementary family of restoration priors.
Existing formulations span residual prediction, latent-space processing,
degradation synthesis, inverse-problem sampling, and stochastic differential
equations
~\cite{li2023diffusionsurvey,liu2024residualRDDM,luo2023refusion,
	yang2023synthesizing,welker2022driftrec,ddnm,IR-SDE,GDP}. These models have
also been adapted to real-world deraining and unified adverse-weather
restoration
~\cite{ozdenizci2023restoringweatherdiff,shen2023rethinkingRainDiff,
	huang2024revivediff,chen2024teachingt3diffusion}. Task-customized
mixture-of-experts prompts further adapt diffusion priors to multiple
compression codecs~\cite{ren2024moediffir}. Alongside these generative
approaches, lifelong, all-in-one, prompt-conditioned, and agent-based methods
seek to handle multiple or previously unseen degradations with a shared model
~\cite{liu2020lira,li2022all-airnet,potlapalli2023promptir,
	li2025hybridagents,xu2024towards}. Perceptual objectives complement pixel-based
criteria when evaluating restoration quality
~\cite{zhang2018lpips}, while semantic-aware adversarial supervision provides
another route to perceptually plausible textures in super-resolution
~\cite{li2024sed}.

Rain-removal research has also expanded beyond isolated rain streaks to the
joint treatment of streaks and adherent drops, stereo and video settings, and
less constrained real-world data
~\cite{chen2023towards,zhang2020beyondRainKITTI,chen2024dual,
	quan2021removingRainDS}. Unpaired learning and improved target construction
address situations in which aligned clean references are unavailable or
ambiguous
~\cite{liu2021unpairedRainDirection,ba2022notGT-Rain}. Recent benchmarks and
task-specific systems further address heavy natural rain, aerial raindrops,
semantic guidance, and mixed rain degradations
~\cite{guo2023skylhp,chang2024uavrain1k,rong2025STRRNet,
	chen2023sparse}. A related line of unified adverse-weather restoration uses
learned prompts, codebook priors, histogram representations, or
condition-specific constraints
~\cite{valanarasu2022transweather,ye2023adverse,
	sun2024restoringhistogram,chen2024teachingt3diffusion}.

Despite this progress, collecting aligned observations of real rain degradation
and clean scenes remains difficult. Many early benchmarks therefore relied on
synthetic degradation
~\cite{hao2019learningRaindropdataset,li2016rainRain12,
	yang2017deepRain100HL,fu2017removingDDN-data,zhang2018densityDID-Data,
	li2019singleRain800,hu2019depthRainCityScapes,li2019heavyOutdoor-Rain,
	jiang2020multiRain13K}. Subsequent datasets increased realism by exploiting
temporal information or transparent surfaces carrying physical droplets
~\cite{wang2019spatialSPAData,qian2018attentiveRainDrop,
	soboleva2021raindropsRaindropdataset,porav2019canRaindropdataset,
	quan2021removingRainDS}. Nevertheless, most available datasets emphasize
daytime capture. Nighttime restoration remains difficult across rain removal
and visibility-enhancement tasks
~\cite{lin2024nightrain,jin2022unsupervised,jin2023enhancing,
	lin2024nighthaze,wei2018deep}, while paired datasets that additionally vary
whether the camera is focused on the raindrops or the background remain rare.

Building on the first two editions~\cite{li2025ntire,ntire26dual_focus}, we
organize LoViF 2026 The Third Challenge on Day and Night Raindrop Removal for
Dual-Focused Images at ECCV 2026. The competition is based on Raindrop
Clarity~\cite{jin2024raindrop}, a real-world benchmark covering the four
combinations of illumination and focus. The third edition retains the
preceding data split and evaluation procedure, providing a consistent basis
for method development and comparison. Overall, 82 participants took part,
and seven teams received final scores and submitted fact sheets. This report
presents the challenge setting, evaluation protocol, final results, and
participating methods.

	\section{Challenge}
\label{sec:challenge}

LoViF 2026 The Third Challenge follows the preceding
editions~\cite{li2025ntire,ntire26dual_focus} and continues to use Raindrop
Clarity~\cite{jin2024raindrop}.
The dataset contains real paired observations
captured during the day and at night, with the camera focused either on the
background or on the adherent raindrops. The competition split consists of
14,139 training images, 407 validation images, and 593 test images and is
identical to that of the second challenge.

The training set comprises 4,713 triplets. Each triplet contains a rainy
input, an intermediate rain-free but potentially blurred image, and the
corresponding clear target. Only rainy inputs are released for validation and
testing; their ground-truth images remain hidden, and restored outputs are
evaluated through the online platform. Retaining the same split maintains the
four imaging conditions and a consistent basis for evaluation.

The challenge compares raindrop-removal systems under a common protocol across
realistic changes in illumination and focus. Daytime, nighttime,
raindrop-focused, and background-focused images are evaluated within the same
benchmark.

\subsection{Evaluation Protocol}

Submissions are evaluated using PSNR, SSIM~\cite{wang2004imagessimloss}, and
LPIPS~\cite{zhang2018lpips}, which characterize pixel fidelity, structural
similarity, and perceptual distance, respectively. Following the preceding
edition, the final ranking
score is defined as
\begin{equation}
	\mathrm{Score} =
	\mathrm{PSNR}_{Y}
	+10\times\mathrm{SSIM}_{Y}
	-5\times\mathrm{LPIPS},
	\label{eq:finalscore}
\end{equation}
where larger PSNR and SSIM values and a smaller LPIPS value are preferred.

PSNR and SSIM are calculated on the Y channel after the restored and reference
images are converted from RGB to YCbCr. For LPIPS, pixel values are first
normalized to $[-1,1]$, and perceptual distance is then computed using the
AlexNet configuration. The score in Eq.~\ref{eq:finalscore} determines the
final ordering.

\subsection{Competition Phases}

The challenge is conducted on CodaBench~\cite{xu2022codabench} in two
successive stages: a development phase and a final testing phase. During
development, participants train with 4,713 triplets, corresponding to 14,139
images, and submit restorations for the 407 validation inputs. For each
submission, the server returns the overall score together with PSNR, SSIM, and
LPIPS, allowing participants to refine their methods under the official
evaluation protocol. In total, the development phase received 715 submissions
from 19 teams.
During testing, participants process 593 inputs while the leaderboard and
reference images remain hidden. The official ranking is determined by
Eq.~\ref{eq:finalscore}. The competition attracted 82 participants, and seven
teams received final scores and submitted the fact sheets used in this report.

This challenge is held as part of the LoViF Workshop, which hosts a series of related challenges, including the Second Real-World All-in-One Image Restoration Challenge~\cite{lovif2026allinone}, the Unified Removal of Raindrops and Reflections Challenge~\cite{lovif2026unifiedremoval}, the Ultra-Low Bitrate Image Compression Challenge~\cite{lovif2026ultralow}, the AIGC Image Compression Challenge~\cite{lovif2026aigc}, the Day and Night Raindrop Removal for Dual-Focused Images Challenge~\cite{lovif2026raindrop}, and the ActPhysCause Challenge~\cite{lovif2026actphyscause}.

\begin{table*}[tp]
	\centering
	\caption{Quantitative results of LoViF~2026 The Third Challenge on Day and
		Night Raindrop Removal for Dual-Focused Images. The best and second-best
		values among the listed teams are highlighted in
		\textcolor{red}{red} and \textcolor{blue}{blue}, respectively.
		``Params.'' and ``GFLOPs'' are reported by the participating teams; a
		trainable parameter count is additionally shown in parentheses when
		provided. A checkmark
		($\checkmark$) indicates the use of ensembles or extra training data,
		while a cross ($\otimes$) indicates otherwise.}
	\resizebox{\textwidth}{!}{
		\begin{tabular}{cc|cccc|cc|c|c|c}
			\toprule
			Team & Leader
			& Final Score $\uparrow$
			& PSNR $\uparrow$
			& SSIM $\uparrow$
			& LPIPS $\downarrow$
			& Params.\,(M)
			& GFLOPs
			& Ensemble
			& Extra Data
			& Rank \\
			\midrule
			Xedit Master & Jiagao~Hu
			& \textcolor{red}{36.9387}
			& \textcolor{blue}{29.3451}
			& \textcolor{blue}{0.8507}
			& \textcolor{red}{0.1827}
			& 545 & 2279 & $\otimes$ & $\checkmark$ & 1 \\
			AIIA-Lab & Zefan~Feng
			& \textcolor{blue}{36.7516}
			& \textcolor{red}{29.3696}
			& \textcolor{red}{0.8533}
			& \textcolor{blue}{0.2302}
			& 18.89 & 504 & $\checkmark$ & $\otimes$ & 2 \\
			NJUST\textendash KMG & Yuhan~Zheng
			& 36.1741 & 28.9229 & 0.8450 & 0.2397
			& 18.89 & 1453 & $\checkmark$ & $\otimes$ & 3 \\
			ULR & Anh-Kiet~Duong
			& 36.0605 & 28.9470 & 0.8383 & 0.2540
			& 364 & 1984 & $\checkmark$ & $\otimes$ & 4 \\
			html5attention & Kostiantyn~Khabarlak
			& 33.0241 & 26.4057 & 0.7868 & 0.2499
			& 106 (84 trainable) & 1008 & $\checkmark$ & $\otimes$ & 5 \\
			More Than JiT & Huilin~Zhao
			& 32.9464 & 26.7333 & 0.7881 & 0.3335
			& 1102.33 & 3079.2 & $\checkmark$ & $\otimes$ & 6 \\
			Bustaaa & Haodian~Wang
			& 31.8615 & 26.0986 & 0.7673 & 0.3821
			& 19.712 & 360 & $\otimes$ & $\otimes$ & 7 \\
			\bottomrule
	\end{tabular}}
	\label{tab:lovif_results}
\end{table*}

	\section{Challenge Results}
\label{sec:results}

Table~\ref{tab:lovif_results} summarizes the final results of the seven teams.
Xedit Master ranks first with a score of 36.9387. It obtains the best LPIPS
of 0.1827 and the second-best PSNR and SSIM, at 29.3451 and 0.8507,
respectively. AIIA-Lab follows with a score of 36.7516 and achieves the best
PSNR of 29.3696 and the best SSIM of 0.8533. NJUST--KMG places third with
36.1741, followed by ULR with 36.0605.

The submitted solutions adopt a range of restoration and inference designs.
ULR combines conditional restoration with model ensembling; html5attention
uses DINO-guided restoration and scene-level fusion; More Than JiT combines
JiT and MSDT predictions; and Bustaaa applies two-stage restoration followed
by scene clustering. The reported parameter counts and computational costs
vary substantially, reflecting different trade-offs between restoration
quality and efficiency. Because the teams measured complexity under different
input and implementation settings, these values do not constitute a controlled
efficiency comparison.

	\section{Teams and Methods}
\label{sec:teams_and_methods}

The teams are presented in ranking order. Unless otherwise stated, all training
settings, parameter counts, computational costs, and runtimes are reproduced
from the final fact sheets and were not measured under a common setup.

\subsection{Xedit Master}

\begin{figure}[t]
	\centering
	\includegraphics[width=\linewidth]{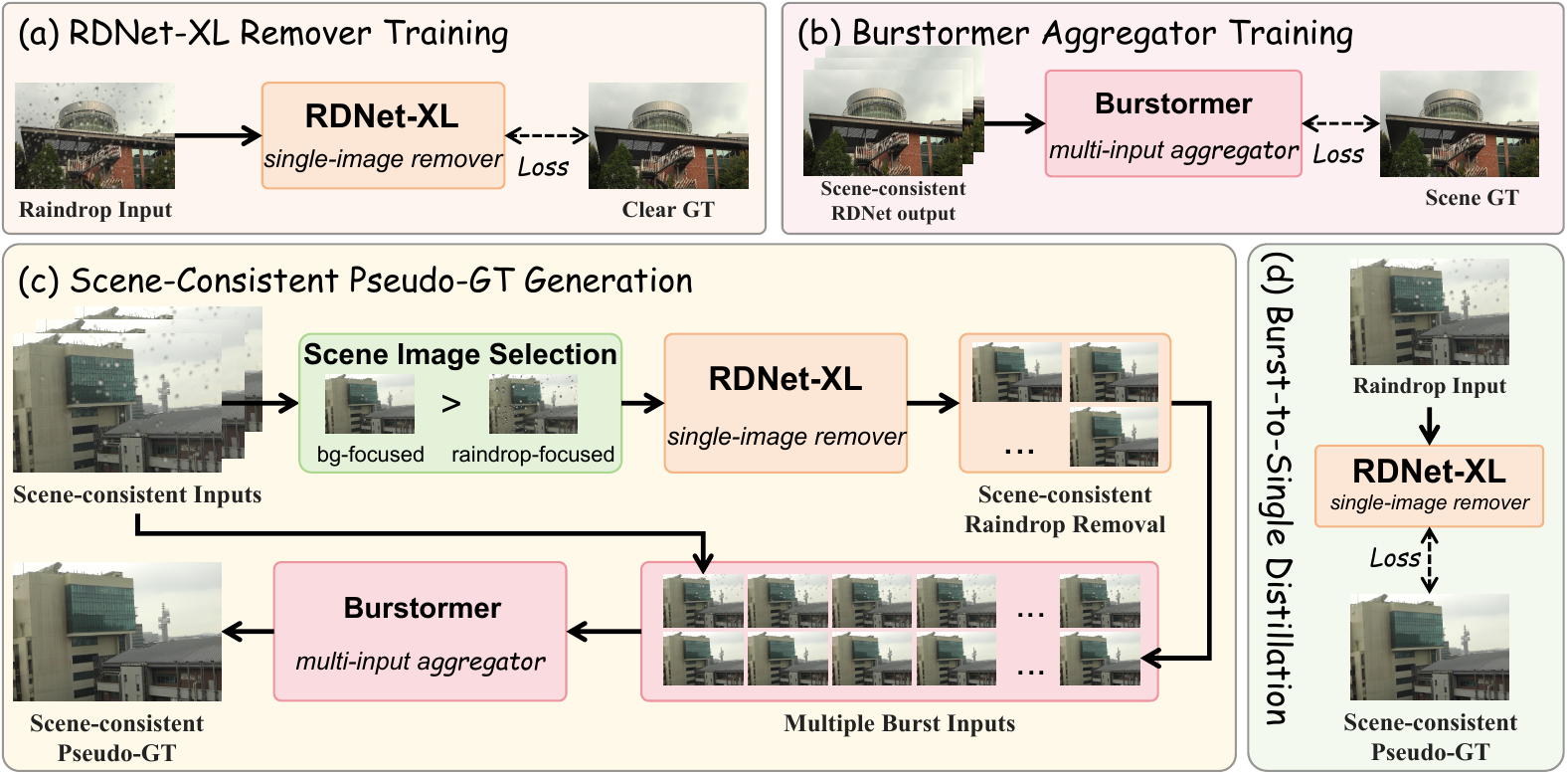}
	\caption{The burst aggregation and distillation pipeline proposed by Team Xedit Master.}
	\label{fig:Xedit_Master}
\end{figure}

Team Xedit Master proposes a scene-consistent burst-to-single distillation
framework, as shown in Fig.~\ref{fig:Xedit_Master}. The method first trains
RDNet-XL, a scaled RDNet~\cite{zhao2025reversible} equipped with a
FocalNet-XL backbone~\cite{yang2022focal}, as a single-image raindrop
remover. Restored images from the same scene are then grouped into
variable-length bursts and processed by a modified
Burstormer~\cite{dudhane2023burstormer}. Its global average pooling is
replaced by spatially aware cross-attention pooling to accommodate bursts of
different lengths. Burstormer aggregates the complementary observations to
generate scene-consistent pseudo-ground truth (pseudo-GT), which is then used
to fine-tune RDNet-XL. Only the resulting single-image model is retained for
the submitted inference pipeline.

\noindent\textbf{Training Details.}
The initial RDNet-XL is trained with the official data and the RDRF,
DeRaindrop, RainDS, and UAV-Rain1k datasets
~\cite{liu2026unified,qian2018attentiveRainDrop,
	quan2021removingRainDS,chang2024uavrain1k}. Its objective combines $\ell_1$,
gradient, SSIM, and LPIPS losses. Burstormer is initialized from
color-denoising weights and trained progressively at resolutions from
$128\times128$ to $480\times480$ using restored bursts from the same scene and
the mean of the corresponding clear images as supervision. The distilled
RDNet-XL is fine-tuned at full resolution with a reduced learning rate. Adam
optimization and cosine annealing are used throughout.

\noindent\textbf{Testing and Implementation Details.}
Only the final distilled RDNet-XL is used at test time; neither burst input nor
model ensembling is required. The PyTorch model has approximately $545$M
parameters and requires about $2279$~GFLOPs for a $720\times480$ image.
Training takes approximately 24 hours for 100 epochs on eight NVIDIA A100
GPUs. Inference takes about 400~ms per image on one A100 using bfloat16
precision.

\subsection{AIIA-Lab}

\begin{figure}[t]
	\centering
	\includegraphics[width=\linewidth]{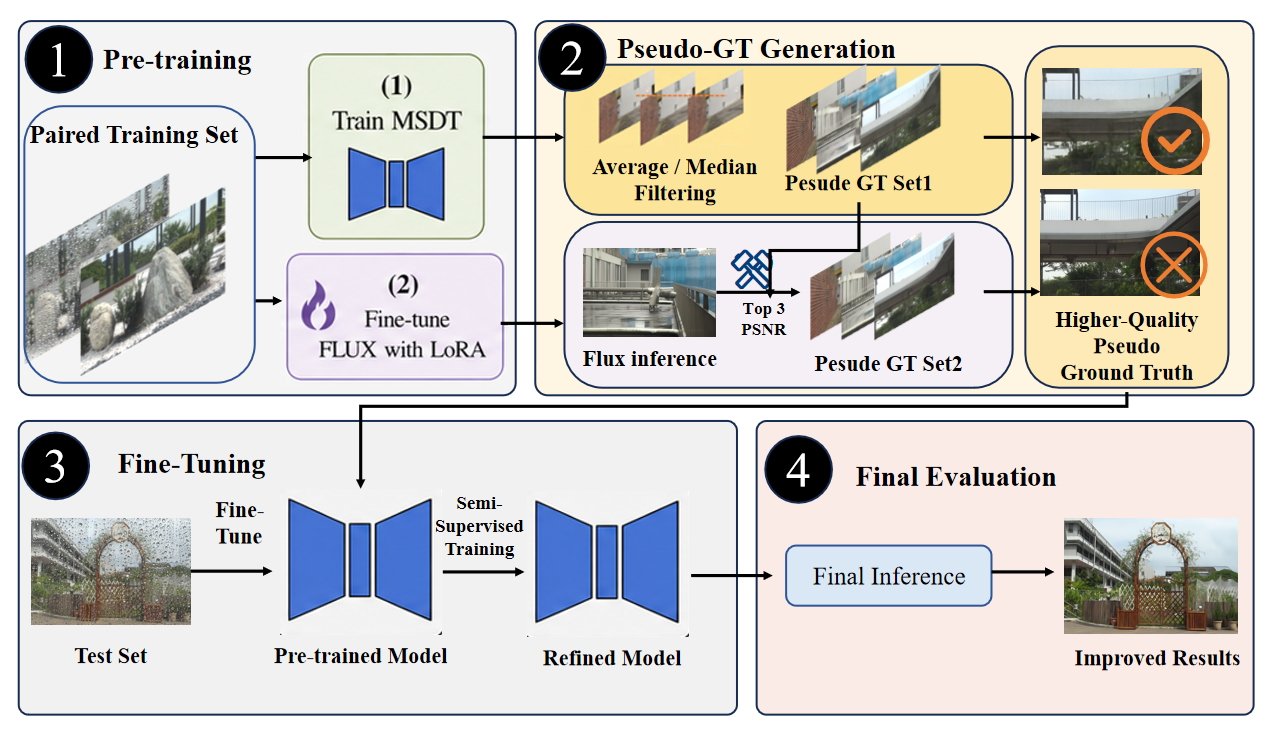}
	\caption{The Dual-PGT framework proposed by Team AIIA-Lab.}
	\label{fig:AIIA_Lab}
\end{figure}

Team AIIA-Lab proposes Dual-PGT, a dual-branch pseudo-ground-truth generation
and test-set refinement framework, as illustrated in
Fig.~\ref{fig:AIIA_Lab}. MSDT~\cite{chen2024rethinkingMSDT} supplies
restorations that serve as structural references for the test inputs. A
complementary FLUX.1-Kontext branch~\cite{labs2025flux}, adapted with
LoRA~\cite{hu2022lora}, targets cases with sharply focused drops over strongly
defocused backgrounds. MSDT outputs from the same scene are aggregated by mean
or median fusion. For each sample assigned to the FLUX branch, the three
FLUX-LoRA candidates with the highest PSNR relative to the MSDT structural
reference are combined by weighted averaging. The team then selects between
the MSDT- and FLUX-based candidates to form the pseudo-GT used to adapt the
final MSDT model.

\noindent\textbf{Training Details.}
MSDT and FLUX-LoRA are first adapted using only the paired competition data.
Starting from the MSDT checkpoint at epoch 72, the model is fine-tuned for a
further 400 epochs. The team's fact sheet reports that this adaptation stage
uses 592 of the 593 released test inputs and their selected pseudo-GTs.
Training uses $256\times256$ patches, a batch size of 3, and Adam with an
initial learning rate of $10^{-4}$ followed by warm-up and cosine annealing. The objective
combines Charbonnier, FFT, edge, and LPIPS losses.

\noindent\textbf{Testing and Implementation Details.}
The final checkpoint is applied using overlapping $256\times256$ windows with
a 128-pixel overlap and Hann-window blending, followed by an inference-time
ensemble. Only the refined MSDT produces the submitted images; FLUX is used
offline for pseudo-GT construction. The final model contains $18.89$M
parameters, requires about $504$~GFLOPs per $256\times256$ input, and takes
approximately 735~ms per full-resolution image on one NVIDIA GeForce RTX 5090
D GPU.

\subsection{NJUST--KMG}

Team NJUST--KMG proposes a scene-aware multi-scale restoration system based on
MSDT~\cite{chen2024rethinkingMSDT}. The Transformer backbone reconstructs
background structures across multiple scales. The team considers both joint
day--night training and separate models for the two illumination regimes.
Selected checkpoints and geometric test-time transformations produce multiple
predictions, which are subsequently combined across repeated observations of
the same scene.

\noindent\textbf{Training Details.}
The model is trained on the official paired Drop-to-Clear data without external
datasets. Random $128\times128$ crops, flips, and rotations are used for data
augmentation. The objective combines pixel-reconstruction,
frequency-consistency, and edge-preserving losses. Optimization uses Adam with
an initial learning rate of $2\times10^{-4}$, a batch size of 8, and 200
epochs. The reported training time is approximately 36 hours on four NVIDIA
A6000 GPUs.

\noindent\textbf{Testing and Implementation Details.}
At inference, selected checkpoints are evaluated with flips and rotations. In
addition to mean and median scene fusion, the final local reliability-aware
fusion estimates candidate quality using gradients, Laplacian responses,
local contrast, cross-result consistency, and median absolute deviation.
Candidates identified as local outliers are rejected before weighted fusion.
The reported
system has $18.89$M parameters, requires approximately $1453$~GFLOPs, and
takes about 1850~ms per image.

\subsection{ULR}

\begin{figure}[t]
	\centering
	\includegraphics[width=\linewidth]{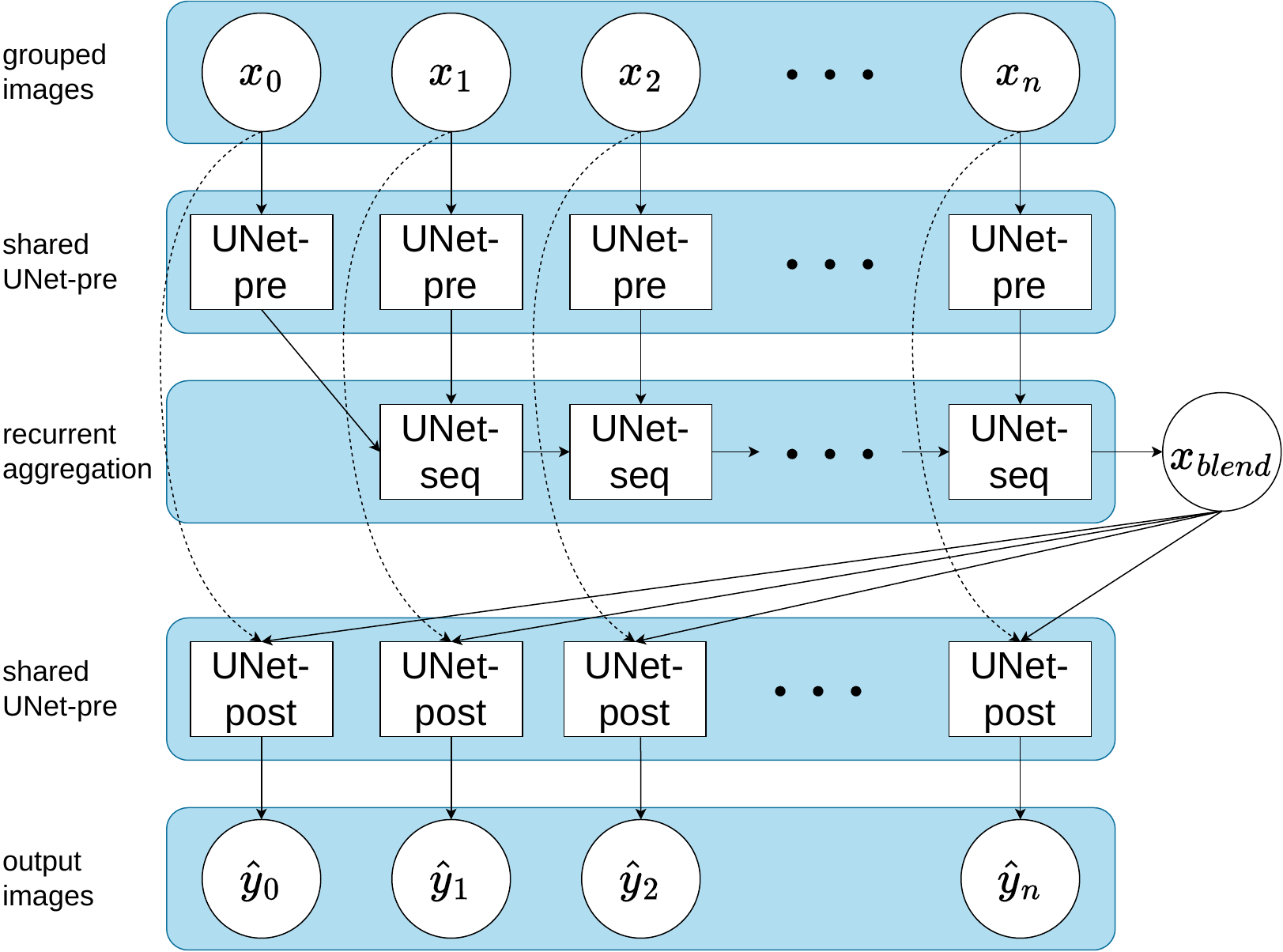}
	\caption{The conditional restoration and model-ensemble framework proposed
		by Team ULR.}
	\label{fig:ULR}
\end{figure}

Team ULR proposes conditional restoration with model ensembling. Training
images are automatically grouped using DINOv3
representations~\cite{simeoni2025dinov3} and Affinity
Propagation~\cite{frey2007clustering}. The resulting group information is
supplied as an additional condition to a U-Net, providing scene-level context
that complements the degraded input and guides reconstruction.

\noindent\textbf{Training Details.}
Training jointly optimizes restoration and contrastive objectives over images
assigned to similar-scene groups. The full loss combines $\ell_1$, MS-SSIM,
LPIPS, and contrastive terms. Each model is trained for 10 epochs using only
the official data, with a learning rate of $10^{-5}$ and a batch size of 2 on
one NVIDIA H100 GPU. The reported training time is 12 hours.

\noindent\textbf{Testing and Implementation Details.}
Four independently trained conditional U-Nets restore each full-resolution
input, and their outputs are averaged to produce the final prediction. The
complete ensemble contains approximately $364$M parameters, requires about
$1984$~GFLOPs, and processes an image in approximately 500~ms on one NVIDIA
H100 GPU.

\subsection{html5attention}

\begin{figure}[t]
	\centering
	\includegraphics[width=0.95\linewidth]{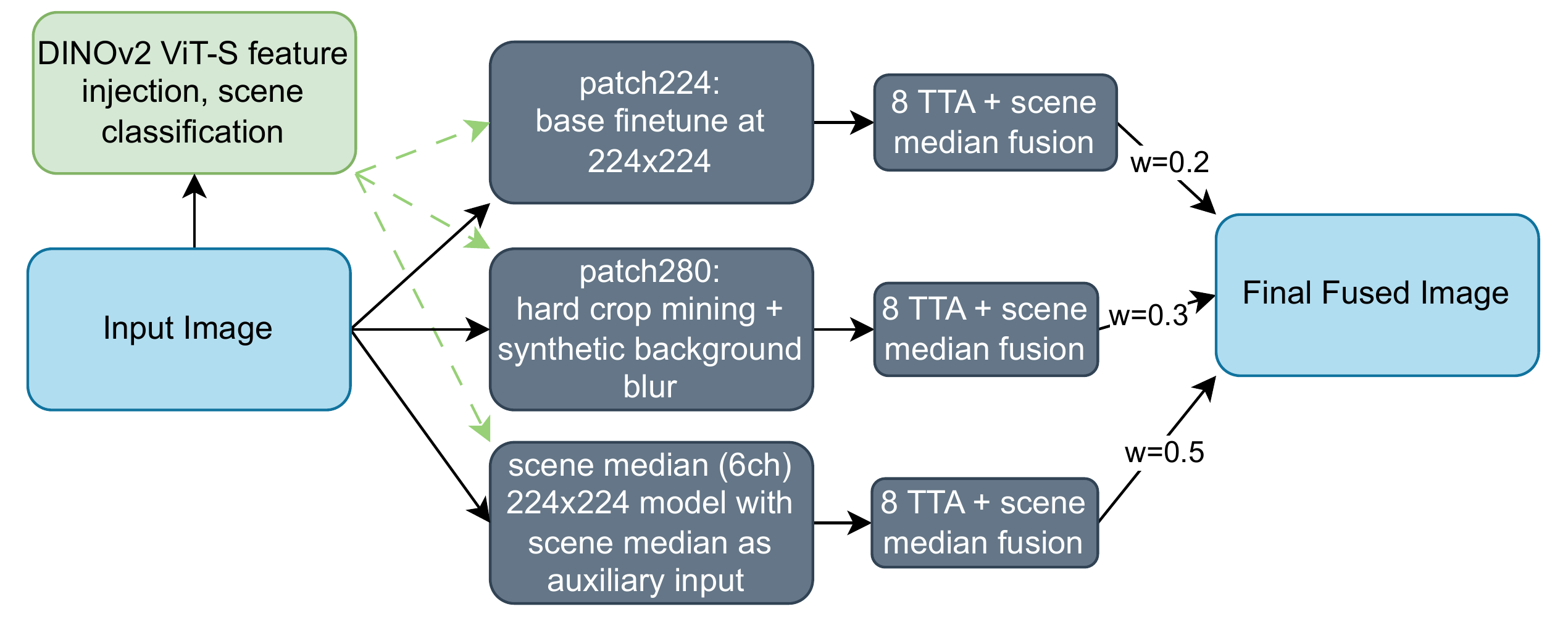}
	\caption{Overview of the three-network HydraRaindropNet restoration
		pipeline submitted by Team html5attention.}
	\label{fig:html5attention}
\end{figure}

Team html5attention proposes HydraRaindropNet, a Restormer
U-Net~\cite{zamir2022restormer_deblur-transformer} augmented by a frozen
DINOv2 ViT-S/14~\cite{oquab2024dinov2}, as shown in
Fig.~\ref{fig:html5attention}. A DINOAdapter projects mid-level DINO features
into spatial maps and injects them at three decoder resolutions. In parallel,
a SceneClassifier maps the DINO class token to one of four day/night and
background-/drop-focused categories. The predicted category drives FiLM
conditioning after each decoder stage.

\noindent\textbf{Training Details.}
Stage~1 trains the model for 250K iterations on $112\times112$ patches.
Stage~2 produces three complementary variants: a patch224 model, a patch280
model with hard-example mining and synthetic drop-focus augmentation, and a
six-channel scene-median model that receives both the rainy frame and the
median of other frames from the same scene. Training uses AdamW, cosine decay
with warm-up, mixed precision, and a combined Charbonnier, gradient, focal
frequency~\cite{jiang2021focal}, and LPIPS loss. The final models use no
external restoration data.

\noindent\textbf{Testing and Implementation Details.}
Each model uses sliding-window inference with Gaussian blending and eight
geometric self-ensemble transforms. Its single-frame output is blended with
the median restoration of the corresponding scene using weights 0.2 and 0.8.
The three processed outputs are then averaged with weights 0.2, 0.3, and 0.5.
The full ensemble contains about $106$M parameters ($84$M trainable), requires
$1008$~GFLOPs, and takes approximately 9.5 seconds per image on an NVIDIA RTX
4090.

\subsection{More Than JiT}

\begin{figure}[t]
	\centering
	\includegraphics[width=\linewidth]{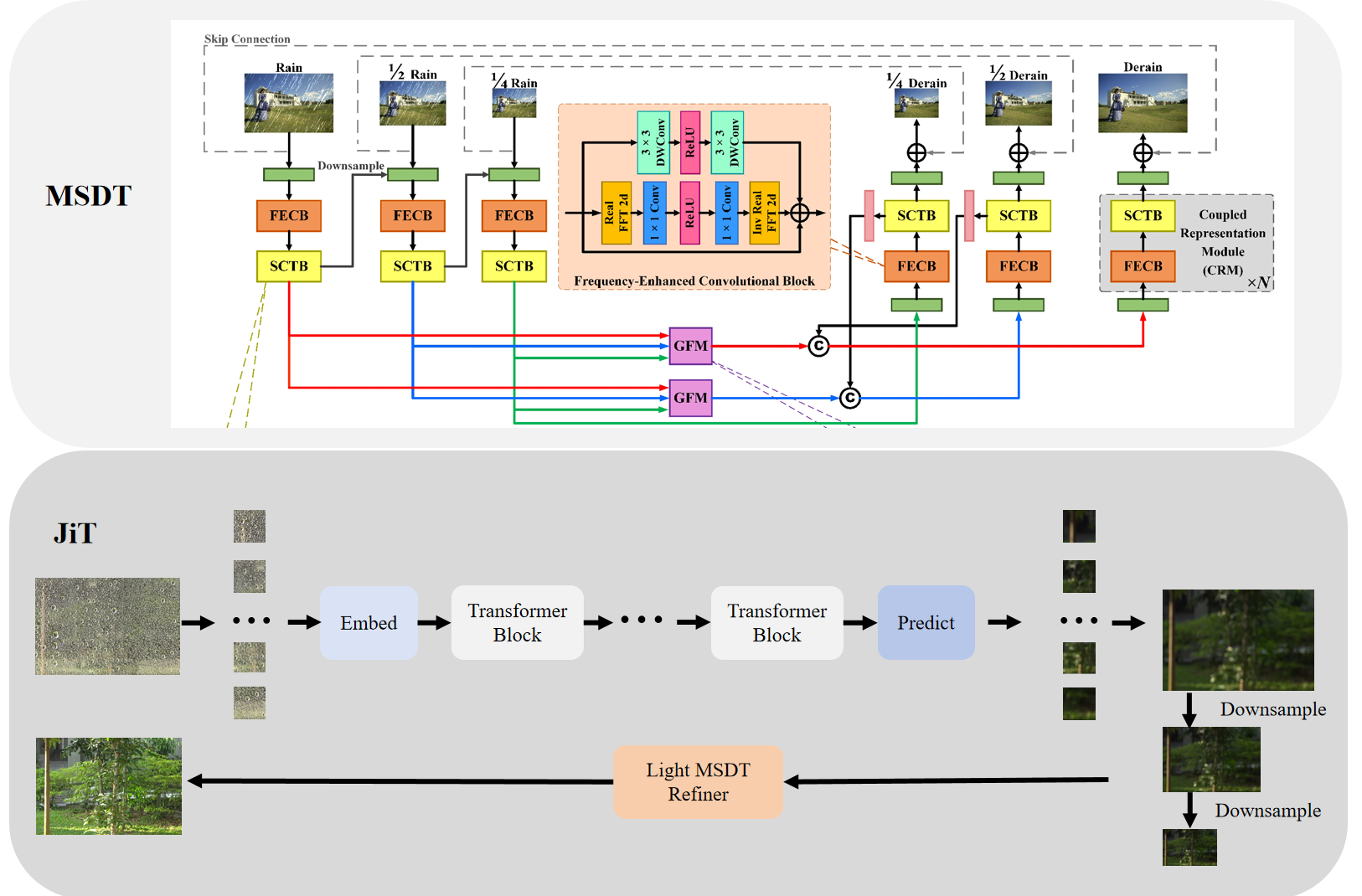}
	\caption{The JiT--MSDT ensemble proposed by Team More Than JiT.}
	\label{fig:More_Than_JiT}
\end{figure}

Team More Than JiT combines two pixel-space Just image Transformer models,
JiT-B and JiT-H~\cite{li2025jit}, with an MSDT
model~\cite{chen2024rethinkingMSDT}, as shown in
Fig.~\ref{fig:More_Than_JiT}. The JiT branches perform scene- and
focus-conditioned restoration, whereas MSDT supplies a scene-agnostic
deraining branch. Each model directly predicts a restored RGB image, allowing
late fusion followed by repeated-scene consistency refinement.

\noindent\textbf{Training Details.}
JiT-B and JiT-H are initialized from checkpoints trained on the official paired
data and are then adapted with pseudo-label pairs generated from challenge
inputs. Each JiT model is followed by a frozen-backbone detail refiner. JiT-B
uses 100 pseudo-label fine-tuning epochs and 300 refiner epochs; JiT-H uses 60
and 300 epochs, respectively. MSDT is fine-tuned for 80 epochs on the same
pseudo-augmented data. JiT training uses random $256\times256$ paired crops,
AdamW, cosine scheduling, exponential moving averages, and scene/focus labels.
No external paired restoration dataset is used.

\noindent\textbf{Testing and Implementation Details.}
The JiT models use tiled inference with lightweight test-time augmentation,
while MSDT uses full-image inference and geometric augmentation. Their outputs
are averaged uniformly. Within each repeated-scene group,
inverse-median-distance consensus selects a group representative and replaces
predictions identified as unstable. The complete three-model system contains
$1102.33$M
parameters, requires about $3079.2$~GFLOPs, and takes 7.38 seconds per image.

\subsection{Bustaaa}

\begin{figure}[t]
	\centering
	\includegraphics[width=\linewidth]{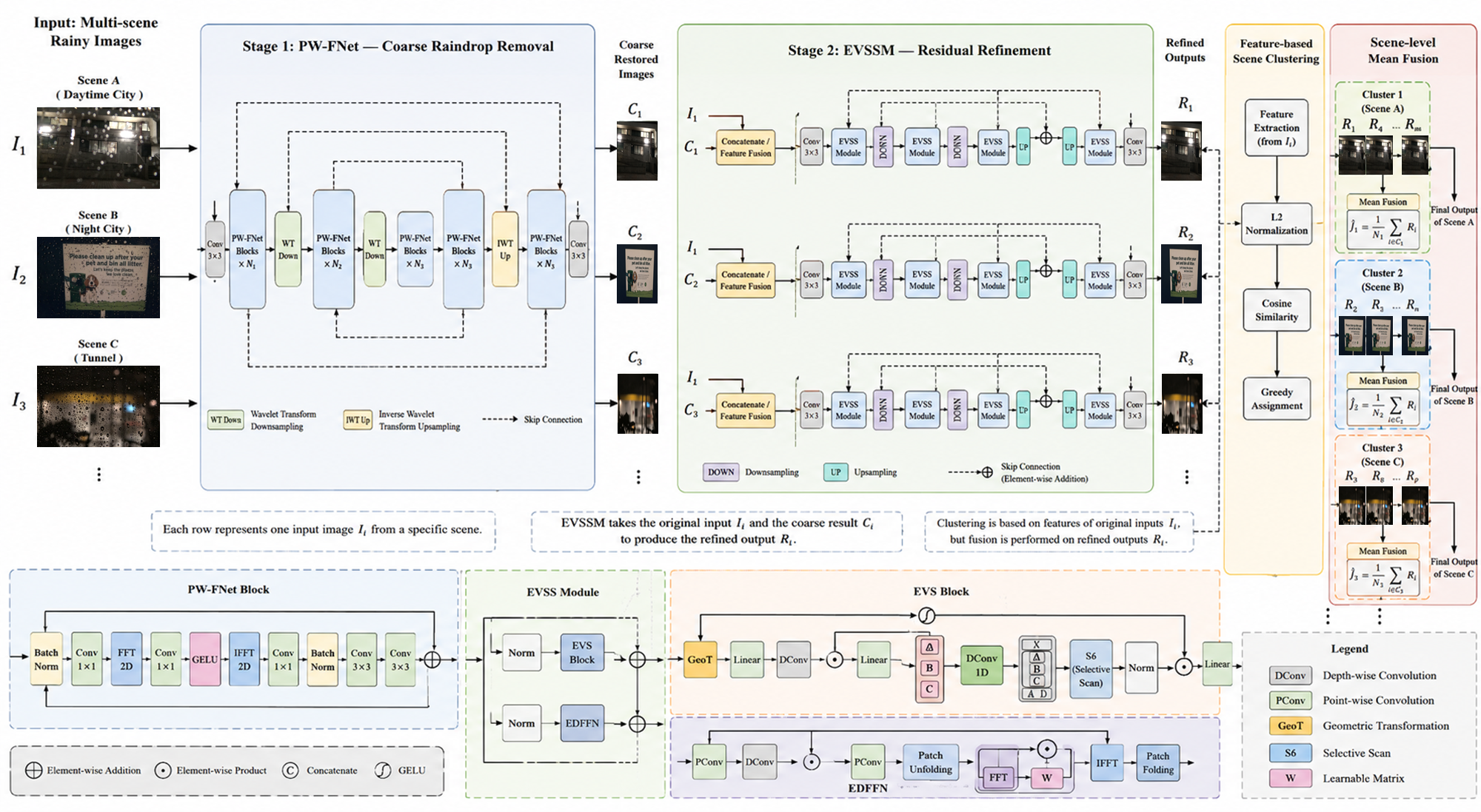}
	\caption{The two-stage restoration and scene-fusion pipeline proposed by Team Bustaaa.}
	\label{fig:Bustaaa}
\end{figure}

Team Bustaaa proposes a two-stage restoration pipeline followed by
feature-based scene clustering and mean fusion, as illustrated in
Fig.~\ref{fig:Bustaaa}. PW-FNet~\cite{jiang2026global} performs the first
restoration stage using pyramid wavelet decomposition and Fourier-domain global
modeling. EVSSM~\cite{kong2025evssm} then refines the output by modeling
long-range spatial dependencies. Global normalized features are extracted from
the input images, and greedy cosine-similarity clustering groups observations
of the same scene. Pixel-wise averaging is applied to the restored images in
each cluster.

\noindent\textbf{Training Details.}
PW-FNet and EVSSM are trained separately from scratch on the official paired
data for 200 epochs each. PW-FNet outputs on the training set form the inputs
for EVSSM training. Both stages use $320\times320$ patches, a batch size of 1,
AdamW with a learning rate of $10^{-5}$, and a combination of $\ell_1$ and
frequency-domain losses. The reported training time is approximately 20 hours
on one NVIDIA RTX 3090 GPU.

\noindent\textbf{Testing and Implementation Details.}
Full-resolution images are processed sequentially by PW-FNet and EVSSM and are
then clustered and fused. No model ensemble, checkpoint ensemble, resizing,
test-time augmentation, external data, or pretrained restoration weights are
used. The two-stage system has $19.712$M parameters, requires about
$360$~GFLOPs per $480\times720$ image, and runs at approximately 1.84 images
per second.

	\appendix

\subsection*{Organizers}
\label{organizers}

\noindent\textit{\textbf{Title:}} LoViF 2026 The Third Challenge on Day and Night
Raindrop Removal for Dual-Focused Images

\noindent\textit{\textbf{Members:}}\\
Suhang Yao\textsuperscript{1}
(\textcolor{magenta}{yshustc@mail.ustc.edu.cn}),\\
Yeying Jin\textsuperscript{2}
(\textcolor{magenta}{jinyeying@u.nus.edu}),\\
Sen Liang\textsuperscript{1}
(\textcolor{magenta}{liangsen@mail.ustc.edu.cn}),\\
Zhibo Chen\textsuperscript{1}
(\textcolor{magenta}{chenzhibo@ustc.edu.cn}), and\\
Xin Li\textsuperscript{1}
(\textcolor{magenta}{xin.li@ustc.edu.cn})

\noindent\textit{\textbf{Affiliations:}}

\noindent\textsuperscript{1}University of Science and Technology of China,
China

\noindent\textsuperscript{2}National University of Singapore, Singapore

\subsection*{Xedit Master}
\noindent\textit{\textbf{Title:}} Burst Aggregation and Distillation for
Dual-Focused Raindrop Removal

\noindent\textit{\textbf{Members:}} Jiagao Hu
(\textcolor{magenta}{hujiagao@xiaomi.com}), Zepeng Wang, Fuhao Li, Yuxuan
Chen, Fei Wang, and Daiguo Zhou

\noindent\textit{\textbf{Affiliations:}}

\noindent MiLM Plus, Xiaomi Inc., China

\subsection*{AIIA-Lab}
\noindent\textit{\textbf{Title:}} Dual-PGT: Dual-Branch
Pseudo-Ground-Truth Refinement for Raindrop Removal

\noindent\textit{\textbf{Members:}} Zefan Feng\textsuperscript{1}
(\textcolor{magenta}{25s103429@stu.hit.edu.cn}), Han
Zhang\textsuperscript{1}, Runzhe Li\textsuperscript{1}, Kui
Jiang\textsuperscript{1}, Xiaopeng Fan\textsuperscript{1}, and Zhenyu
Ding\textsuperscript{2}

\noindent\textit{\textbf{Affiliations:}}

\noindent\textsuperscript{1}Harbin Institute of Technology, China

\noindent\textsuperscript{2}ModaLeap, China

\subsection*{NJUST--KMG}
\noindent\textit{\textbf{Title:}} Scene-Aware Multi-Scale Raindrop
Restoration with Robust Adaptive Ensemble Fusion

\noindent\textit{\textbf{Members:}} Yuhan Zheng
(\textcolor{magenta}{zhengyuhan@njust.edu.cn}), Haotian Si, Changtong Wu,
Yixuan Li, and Yang Yang

\noindent\textit{\textbf{Affiliations:}}

\noindent Nanjing University of Science and
Technology, China

\subsection*{ULR}
\noindent\textit{\textbf{Title:}} Conditional Image Restoration with Model
Ensembling

\noindent\textit{\textbf{Members:}} Anh-Kiet Duong
(\textcolor{magenta}{anh.duong@univ-lr.fr}), Petra Gomez-Kr\"amer, and
Jean-Michel Carozza

\noindent\textit{\textbf{Affiliations:}}

\noindent La Rochelle University, France

\subsection*{html5attention}
\noindent\textit{\textbf{Title:}} HydraRaindropNet

\noindent\textit{\textbf{Members:}} Kostiantyn Khabarlak
(\textcolor{magenta}{habarlack@gmail.com})

\noindent\textit{\textbf{Affiliations:}}

\noindent Dnipro University of Technology,
Dnipro, Ukraine

\subsection*{More Than JiT}
\noindent\textit{\textbf{Title:}} Scene-Aware JiT--MSDT Ensemble for
Dual-Focused Day/Night Raindrop Removal

\noindent\textit{\textbf{Members:}} Huilin Zhao\textsuperscript{1}
(\textcolor{magenta}{huilin.zhao@connect.polyu.hk}),\\
Xing Xu\textsuperscript{2}, Chuan Chen\textsuperscript{3}, Yeming
Lao\textsuperscript{4}, and Wenjing Xun\textsuperscript{1}

\noindent\textit{\textbf{Affiliations:}}

\noindent\textsuperscript{1}The Hong Kong Polytechnic University, Hong Kong
SAR, China

\noindent\textsuperscript{2}University of Science and Technology of China,
China

\noindent\textsuperscript{3}Technical University of Munich, Germany

\noindent\textsuperscript{4}Ghent University, Belgium

\subsection*{Bustaaa}
\noindent\textit{\textbf{Title:}} Two-Stage Image Restoration with
Feature-Based Scene Clustering and Mean Fusion

\noindent\textit{\textbf{Members:}} Haodian Wang
(\textcolor{magenta}{whd593666621@163.com})

\noindent\textit{\textbf{Affiliations:}}

\noindent University of Science and Technology
of China, China

	\section*{Acknowledgments}
This work was supported in part by NSFC under Grant 62601006 and the Fundamental Research Funds for the Central Universities(No. WK2100250064).

	{\small
		\bibliographystyle{splncs04}
		\bibliography{main}
	}
	
\end{document}